\pdfoutput=1
\documentclass[sigconf,nonacm]{acmart}
\usepackage{booktabs}
\usepackage{ifthen}

\usepackage{listings}
\usepackage{xcolor}
\begin{document}

\title{Teaching a Language Model to Dose Chemotherapy with Reinforcement Learning}

\author{Scott Goldin}
\author{Tasnim Alam}

\begin{abstract}
Chemotherapy dosing is a control problem: too little drug lets the tumor grow, and too much harms healthy tissue. We fine-tune two open language models, Qwen3 8B and MedGemma 4B, with PPO to choose doses in the AhnChemoEnv simulator, using 4-bit LoRA adapters on one consumer GPU, and test every policy on the same 100 unseen simulated patients. The environment's reward pays a policy to let hard-to-treat patients die, and a model trained on it learned to stop treating. A constant death penalty during training fixes this and keeps 23 more patients alive. With the corrected reward, MedGemma improves from 54 to 85 surviving patients, matching full-dose chemotherapy with half the drug. A small conventional PPO agent reaches the same survival with less drug, so in this simulator the language model matches conventional RL but does not beat it.
\end{abstract}


\maketitle

\section{Introduction}
An estimated 10 million patients worldwide need chemotherapy every year \cite{wilson2019chemo}. This life-saving care hinges on a control problem.  A dose that is too small lets the tumor grow. A dose that is too large damages healthy tissue and the immune system, and can endanger the patient. 

The current process of chemotherapy dosing starts with the protocol dose, which is typically near the \textit{maximum tolerated dose} (MTD). The MTD is set in Phase 1 clinical trials, and the process for discovering it is called the 3+3 design. In this design, a cohort of three patients is enrolled at a given dose. If none of them has a severe side effect, called a dose-limiting toxicity (DLT), the dose is escalated for the next cohort. If one of the three experiences a DLT, three more patients are enrolled at the same dose. Escalation stops when at least two of the three to six patients at a dose level have a DLT, and the MTD is set one level below that dose.

The MTD is typically expressed in $\mathrm{mg/m^2}$, and the dose is scaled to a patient in proportion to their body surface area (BSA). This methodology was first proposed in 1958 \cite{pinkel1958bsa} as a way to scale cytotoxic drug dosages from animal to human studies. Some protocols have been developed for chemotherapy using pharmacokinetic models; however, much of drug dosing still scales with BSA. BSA is a coarse proxy that ignores many patient differences affecting how a drug acts.

Chemotherapy is typically given in cycles. After each cycle, clinicians review patient data and make decisions for the next cycle. The decisions are often to continue with a full dose, reduce the dose, or swap out the drug.

Current dosing practice has several limitations. BSA scaling does not account for how cytotoxic drugs are eliminated, and drug clearance varies widely between patients in ways unrelated to body surface area, so patients given the same BSA-scaled dose can have very different drug exposure and many may be underdosed \cite{gurney2002dose,newell2002surface}. Selecting doses by the MTD is also increasingly questioned: the FDA's Project Optimus now asks drug developers to justify an optimized dose rather than defaulting to the highest tolerated one \cite{shah2021conundrum}. Finally, dosing adapts only coarsely. Patient data are reviewed between cycles, and doses are usually changed in fixed steps, often only after toxicity has occurred. These limitations motivate dosing policies that adapt to each patient's observed response from cycle to cycle, which leads us to treat chemotherapy dosing as a sequential control problem that can be learned with reinforcement learning.

In this paper we ask whether a language model can learn to dose chemotherapy through reinforcement learning, and whether it then does better than the same model untrained, simple fixed-dose rules, and a conventional RL agent. Language models read a patient's state written as text and already carry medical knowledge, but they are not trained to act well in a particular environment. We fine-tune two open models, Qwen3 8B and MedGemma 4B, with PPO in a simulated cancer patient, using 4-bit quantization and LoRA adapters so that training fits on one 16 GB consumer GPU. Our contributions are (1) a text interface and PPO pipeline for dosing in AhnChemoEnv; (2) the finding that the environment's own reward pays a policy to let hard-to-treat patients die, and a death-penalty fix; and (3) an evaluation on 100 unseen patients against untrained models, fixed-dose rules, and conventional DQN and PPO agents. Code is available at \url{https://github.com/scogold/LLM-Based-Reinforcement-Learning-for-Chemo-Dosing}.

\subsection{AhnChemoEnv}
\begin{figure}
    \centering
    \includegraphics[width=1\linewidth]{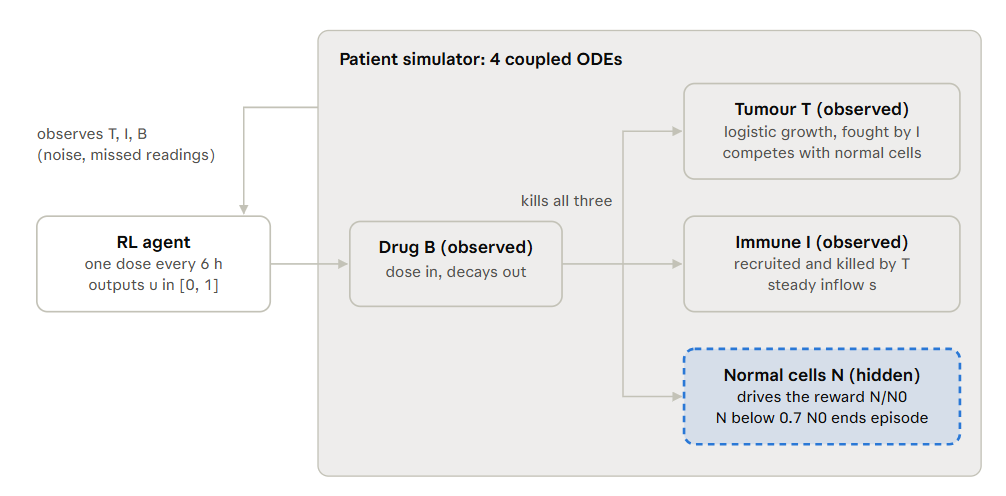}
    \caption{The AhnChemoEnv ODE model: normal, tumor and immune cells and the drug concentration, and how they interact.}
    \Description{Diagram of the interactions between normal cells, tumor cells, immune cells and the drug in the AhnChemoEnv model.}
    \label{fig:ahnchemo}
\end{figure}

We use the AhnChemoEnv simulator from DTR-Bench \cite{luo2024dtrbench}. It models normal cells, tumor cells, immune cells, and the drug concentration with four different ordinary differential equations (ODEs), building on the tumor model of de Pillis and Radunskaya \cite{depillis2001tumor} and the chemotherapy scheduling setup of Ahn and Park \cite{ahn2011drug}. In the model, the tumor and normal cells both grow, the immune cells attack the tumor, the tumor cells kill the normal cells, and the drug kills all three types of cells at different rates (Figure~\ref{fig:ahnchemo}).

The action is the amount of drug to give, which the environment defines as a continuous value between 0 and 1. We discretize it into five levels, labeled A to E, for doses of 0, 0.25, 0.5, 0.75 and 1.0. This gives the LLM a fixed set of single-token answers whose probabilities can be read directly from a softmax over their logits.

Each step in the model represents 6 hours. We experimented on a time window of 600 steps, equivalent to 150 days. The episode ends either at the end of the 150 days, or when normal cells fall below 70\% of their starting level, which represents patient death.

The environment offers several settings that add noise to the simulation. We use setting 2, which adds 10\% variation to each simulated patient's pharmacokinetics and pharmacodynamics (PK/PD), that is, how the body processes the drug and how the drug affects the body.

\section{Related Work}
\paragraph{RL for chemotherapy dosing.}
Ahn and Park applied a natural actor-critic method to an ODE model of tumor, normal and immune cells, with the goal of shrinking the tumor and the drug amount while keeping normal and immune cells at adequate levels \cite{ahn2011drug}. Their learned schedule was close to injecting drug continuously from the start for a period, and it beat conventional pulsed chemotherapy in simulation. DTR-Bench packages simulators of this kind, including the chemotherapy environment we use, behind a common interface for benchmarking RL methods on dynamic treatment regimes \cite{luo2024dtrbench}. These agents are small networks, each trained from scratch for one task. We include two of them, DQN \cite{mnih2015dqn} and PPO from Stable-Baselines3 \cite{raffin2021sb3}, as baselines.

\paragraph{LLMs as treatment planners.}
Luo and Zhu tested open LLMs as dynamic treatment planners in a type 1 diabetes simulator, with no training, and compared them with trained RL agents \cite{luo2025llmdtr}. LLMs with clinical rules in the prompt were competitive on the easier patient group, but they made errors such as arithmetic mistakes and over-aggressive dosing, and the authors point to hybrid or fine-tuned approaches as the next step. Liu et al.\ combine LLM fine-tuning with RL using environment feedback on the same diabetes simulator, and report better results than both pure RL and pure LLM policies \cite{liu2024bestofboth}. We take the same direction, but in a chemotherapy environment, with PPO fine-tuning of 4-bit LLMs on a single consumer GPU. We also compare against conventional RL agents, and we study how the reward design changes what the model learns.

\paragraph{RL fine-tuning of language models.}
PPO \cite{schulman2017ppo} with generalized advantage estimation \cite{schulman2016gae} is the algorithm behind reinforcement learning from human feedback \cite{ouyang2022instructgpt}. LoRA \cite{hu2022lora} and QLoRA \cite{dettmers2023qlora} train only a small set of added weights on top of a frozen, quantized model, which is what lets us train 4- to 8-billion-parameter models on one GPU.

\section{Methodology}
\begin{figure*}[t]
  \centering
  \includegraphics[width=0.92\textwidth]{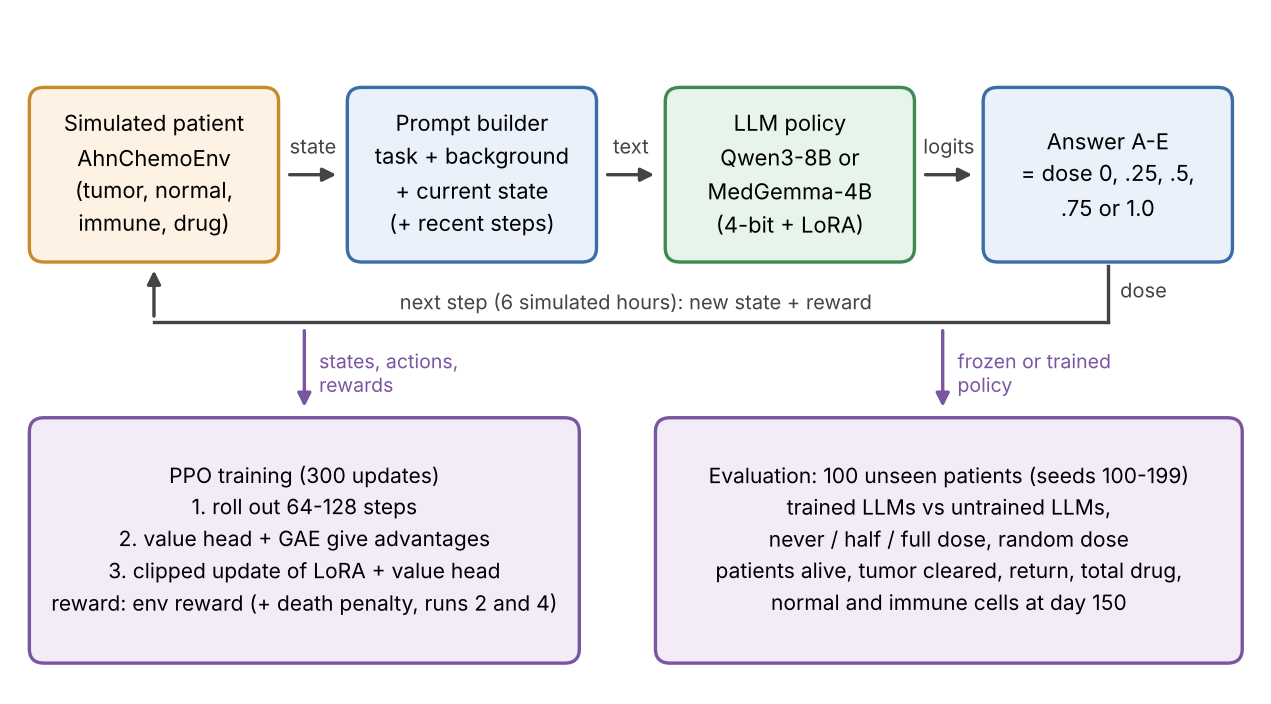}
  \caption{Workflow. Top: at every 6-hour step the patient state is turned into a prompt, the LLM picks a dose letter, and the simulator returns the next state and reward. Bottom: PPO updates the model from the collected rewards; the frozen or trained policy is then evaluated on 100 unseen patients.}
  \Description{Flow diagram: simulated patient to prompt builder to LLM to dose letter and back to the patient, with PPO training and evaluation boxes below.}
  \label{fig:workflow}
\end{figure*}

Figure~\ref{fig:workflow} shows the whole workflow. A simulated patient produces a state, a prompt builder turns it into text, the LLM answers with a dose letter, and the simulator returns the next state and a reward. PPO uses those rewards to update the model. Finally, we evaluate every policy on the same unseen patients.

\subsection{PPO Background}
Reinforcement learning (RL) trains an agent to choose actions that maximize cumulative reward, learning from interaction with an environment rather than from labeled examples. We use a policy gradient method, which directly adjusts the parameters $\theta$ of a policy $\pi_\theta(a \mid s)$ to increase expected return \cite{sutton2000pg}. Methods in this family include REINFORCE \cite{williams1992reinforce}, TRPO \cite{schulman2015trpo}, GRPO \cite{shao2024grpo} and the one we use, proximal policy optimization (PPO) \cite{schulman2017ppo}.

PPO alternates between two phases. It first collects a \emph{rollout}: a fixed number of steps of states, actions and rewards under the current policy $\pi_{\theta_{\mathrm{old}}}$. It then updates the policy for several epochs of minibatch gradient steps on that data. Reusing the data in this way is only safe if the policy stays close to the one that collected it, so PPO limits the size of each update with a clipped objective. With the probability ratio $\rho_t(\theta) = \pi_\theta(a_t \mid s_t) / \pi_{\theta_{\mathrm{old}}}(a_t \mid s_t)$, the objective is
\begin{equation}
  L^{\mathrm{CLIP}}(\theta) = \mathbb{E}_t\!\left[\min\!\left(\rho_t(\theta)\,\hat{A}_t,\;
  \mathrm{clip}\!\left(\rho_t(\theta),\, 1-\epsilon,\, 1+\epsilon\right)\hat{A}_t\right)\right],
  \label{eq:ppo-clip}
\end{equation}
where $\hat{A}_t$ is an estimate of the advantage of action $a_t$ in state $s_t$, that is, how much better the action was than the policy's average behavior in that state. The clip removes any gain from moving the ratio outside $[1-\epsilon,\, 1+\epsilon]$, which keeps the new policy near the old one. We use $\epsilon = 0.2$.

The advantages come from generalized advantage estimation (GAE) \cite{schulman2016gae}, which uses a learned value function $V(s)$ that predicts the expected return from state $s$. GAE first computes the one-step error
\begin{equation}
  \delta_t = r_t + \gamma V(s_{t+1}) - V(s_t),
  \label{eq:td-error}
\end{equation}
and then sums these errors over the rest of the rollout with exponentially decaying weights:
\begin{equation}
  \hat{A}_t = \sum_{l=0}^{T-t-1} (\gamma\lambda)^l\, \delta_{t+l},
  \label{eq:gae}
\end{equation}
where $T$ is the rollout length. The value function plays two roles here. Subtracting $V(s_t)$ makes it a baseline, which reduces the variance of the gradient. And when the rollout ends before the episode does, $V(s_T)$ stands in for the rewards that were not observed, which is called bootstrapping. The parameter $\lambda$ trades bias against variance: $\lambda = 0$ relies entirely on the value function, and $\lambda = 1$ relies entirely on the observed rewards. We use $\gamma = 0.99$ and $\lambda = 0.95$.

The value function is trained alongside the policy by regressing $V(s_t)$ onto the return targets $\hat{A}_t + V(s_t)$. The full objective adds this value loss and an entropy bonus that discourages the policy from collapsing onto one action too early:
\begin{equation}
  L(\theta) = L^{\mathrm{CLIP}}(\theta) - c_v\, L^{V}(\theta) + c_e\, \mathbb{E}_t\!\left[H\!\left(\pi_\theta(\cdot \mid s_t)\right)\right],
  \label{eq:ppo-full}
\end{equation}
with entropy coefficient $c_e = 0.01$.

\subsection{Our Agent}
The agent is an open-source LLM that chooses a chemotherapy dose for a simulated patient at every step. We use two base models, Qwen3 8B and MedGemma 4B. At each step the agent receives a structured prompt describing the patient and answers with one of five letters, A to E, each matching a dose level in AhnChemoEnv. The policy $\pi_\theta(a \mid s)$ is a softmax over the model's next-token scores for those five letters, so the LLM itself is the PPO policy.

The base model is loaded in 4-bit precision, and its weights stay frozen. We train only a LoRA adapter (rank 16, $\alpha = 32$) on the query, key, value, and output projections of the attention layers, and a value head. The value head is a single linear layer that maps the LLM's final hidden state to a scalar value $V(s)$. The adapter uses a learning rate of $10^{-5}$ and the value head $10^{-4}$. Because the value head starts untrained, the first 5 updates train it alone, so that the policy is not updated from advantages computed with a random value function.

Each update collects a short rollout from several simulated patients in parallel: 16 steps from each of 4 patients (64 steps) in run~1, and 16 steps from each of 8 patients (128 steps) in runs 2--4. Episodes last up to 600 steps, so a rollout covers only a small part of one. Each patient's episode continues across updates, and the value head's estimate at the end of the rollout stands in for the rest of the episode. The policy is then optimized on the rollout with minibatches of 16, for 4 epochs in run~1 and 2 epochs in runs 2--4. Every run uses 300 updates, for a total of 19{,}200 environment steps in run~1 and 38{,}400 in runs 2--4.

Three mechanisms keep the fine-tuned policy close to the pretrained model and its prior knowledge. The clipped objective limits each update (Equation~\ref{eq:ppo-clip}). The learning rate is low. We stop an update early when the approximate KL divergence between the old and new policy exceeds 0.05, which happened in 31 to 104 of the 295 policy updates depending on the run (Table~\ref{tab:training-health}).

\subsection{Base Models}
\textbf{Qwen3 8B} \cite{qwen3blog} is a general-purpose transformer language model with 8.2 billion parameters and the base model for three of our four runs. It was post-trained in part on data distilled from a larger Qwen3 model. It supports chain-of-thought reasoning, which we turned off so that the model answers with a single token.

\textbf{MedGemma 4B} is a 4-billion-parameter multimodal medical model from Google \cite{sellergren2026medgemma}. We use the instruction-tuned MedGemma 1.5 release (\texttt{google/medgemma-1.5-4b-it}) \cite{medgemma15card}. It was trained with distillation from a much larger teacher model and on large amounts of medical text and images.

\subsection{Original Reward}

In our initial experiments, we used the built-in environment reward from
\texttt{AhnChemoEnv} \cite{luo2024dtrbench}, defined as follows:

\begin{lstlisting}
reward = N / N0 - T / T0 + I - action
if terminated:
    return -100
\end{lstlisting}

Here, $N$ is the number of normal cells and $N_0$ is the initial number of
normal cells, so the ratio $N/N_0$ rewards keeping healthy tissue alive.
Similarly, $T$ is the number of tumor cells and $T_0$ is the initial number
of tumor cells; subtracting $T/T_0$ penalizes the agent for failing to kill
tumor cells. $I$ is the number of immune cells, which rewards a strong immune
response. Unlike the other two cell terms, it is not divided by its starting
value. Finally, \texttt{action} is the dose rate chosen by the agent,
$a \in \{0, 0.25, 0.5, 0.75, 1\}$ in our discretized setting, which penalizes
large doses. If the episode terminates because the patient dies, the agent
instead receives a single penalty of $-100$.

\subsection{Modified Reward Function}
\label{sec:reward-correction}

When we examined the results of our first training run, we found a serious
flaw in the environment's reward. On an initial evaluation of 20 patients
(seeds 100--119), the untrained Qwen3 8B model earned the highest mean return
(112.6), followed by the never-treat baseline (79.3). These two policies also
let the most patients die (55\% and 60\%). The always-full-dose policy had the
fewest deaths (15\%) but the lowest return ($-213.9$). Under this reward, the
policies that lost the most patients scored best.

The cause is the way the environment rewards death. When the patient dies, the
episode ends with a single reward of $-100$. A patient who is kept alive keeps
receiving a reward at every step of the 600-step episode, and while drug is
being given or a tumor remains, that reward is negative: as low as $-2.2$ per
step in our evaluation runs. Over a full episode these losses can far exceed
the one-time cost of dying (one surviving patient accumulated $-1{,}025$). The
effect is clearest on the 46 patients who survive under full-dose treatment but
die without it. For these patients, letting them die (never treat) earns a mean
return of $-167.9$, while saving them (always full dose) earns $-331.4$, and
dying scores higher for 70\% of them. In effect, the reward pays the policy to
let hard-to-treat patients die.

To correct this, we add a constant penalty of 300 on death during training.
With $r_t$ the environment's reward at step $t$, the training reward is
\begin{equation}
  r'_t =
  \begin{cases}
    r_t - 300 & \text{if the patient dies at step } t,\\
    r_t       & \text{otherwise,}
  \end{cases}
  \label{eq:death-penalty}
\end{equation}
so a death now costs $-400$ in total. A patient counts as dead when the
environment terminates the episode because normal cells fall below 70\% of
their starting level; reaching the 600-step limit is not penalized. With
discount factor $\gamma = 0.99$, the discounted cost of keeping a patient
alive from any step is at most $2.2/(1-\gamma) \approx 220$. Because
$400 > 220$, death is always worse than survival under the training reward.
The penalty is constant rather than dependent on the day because the policy
does not observe the day. It is applied only during training; all evaluation
reports the environment's own reward, so returns remain comparable with
DTR-Bench. 

\subsection{Prompt Design}
\label{sec:prompt-design}
At every step the model gets a system message and a user message. The system message says that the model controls chemotherapy dosing for a simulated cancer patient, that each step is 6 hours, and that the goal is to shrink the tumor while keeping normal and immune cells healthy and using as little drug as needed. It lists five answer options, A to E (no drug, low, medium, high and maximum), with dose rates of 0, 0.25, 0.5, 0.75 and 1.0, and asks the model to reply with only one letter. The user message gives the current tumor cells, immune cells and drug level in the blood. The model never sees the normal cells. Numbers are printed with enough digits that a very small tumor does not show up as zero.

When history is turned on, the prompt also says whether each value is rising, falling or flat compared with the previous step, shows the tumor size as a percentage of the oldest step shown, and lists up to 6 earlier steps in a short table. We added history because every patient starts in the same state. Patients differ mainly in how they respond to the drug, and that only shows up as a trend over several steps.

All reported runs use an \emph{expert} prompt that adds background knowledge: the drug kills tumor cells but also harms normal cells, the drug stays in the blood so a high drug level means a recent dose is still acting, immune cells help fight the tumor, and the drug should be reduced or stopped when the tumor is very small. Runs 2 to 4 include history and run~1 does not.

The model does not write free text. We turn off Qwen3's thinking mode, end the prompt right after the assistant turn begins, and read the model's next-token scores for the five letters A to E only. A softmax over those five scores is the policy. This guarantees a valid dose at every step and gives PPO the action probabilities it needs. We checked each model's chat template and confirmed that the letters are single tokens.

For both Qwen3 8B and MedGemma 4B, the untrained models were very reluctant to provide large doses of chemotherapy (see Table~\ref{tab:untrained-dose-probs}). Both models chose dose B most often. On MedGemma 4B, the untrained model's decisions collapsed onto option B, which it picked 94.9\% of the time. Without patient history, Qwen3 8B picks A or B for 99\% of actions; with history, this drops to 83.4\%. None of the untrained models ever selected a full dose. Only Qwen3 8B with a history prompt ever selected D, and even then in only 0.6\% of all cases. We do not know the cause of this reluctance; one possibility is a preference against potentially dangerous actions instilled during safety post-training. That caution may suit a chatbot, but here it leads to underdosing, which motivates fine-tuning the models for this task.

\begin{table}[t]
  \centering
  \caption{Dose choices of the untrained (zero-shot) models: share of all
    steps on the 100 test patients at each dose option, from none (A) to
    full (E). Each row sums to 1. The most frequent option is in bold.}
  \label{tab:untrained-dose-probs}
  \begin{tabular}{l l *{5}{r}}
    \toprule
    Model & Prompt & A & B & C & D & E \\
          &        & (none) & & (half) & & (full) \\
    \midrule
    Qwen3 8B    & No history & 0.428 & \textbf{0.562} & 0.010 & 0.000 & 0.000 \\
    Qwen3 8B    & History    & 0.341 & \textbf{0.493} & 0.160 & 0.006 & 0.000 \\
    MedGemma 4B & History    & 0.036 & \textbf{0.949} & 0.015 & 0.000 & 0.000 \\
    \bottomrule
  \end{tabular}
\end{table}

\subsection{Evaluation Setup}
All policies are scored by the same evaluation script on the same 100 test patients (seeds 100 to 199). Each seed creates one patient with its own drug response, and every policy plays one full episode of up to 600 steps (150 days) with each patient. The episode ends early if the patient dies. The language models take their most likely action letter at each step, the conventional agents take their most likely action, and the random baseline uses a fixed random seed.

We compare the trained models against these baselines:
\begin{itemize}
  \item Never treat (always A).
  \item Always half dose (C).
  \item Always full dose (E).
  \item A random dose.
  \item Two conventional RL agents (see below).
  \item Each language model before training, with its adapter switched off and the same prompt.
\end{itemize}
The agent sees only the tumor, immune and drug values, but we compute all metrics from the true simulator state, including normal cells. We use the environment's own reward for every policy. The extra death penalty is only used during training, so returns stay comparable across methods.

\subsection{Metrics}
For each patient we record:
\begin{itemize}
  \item \emph{Alive}: the episode did not end in death, which happens when normal cells fall below 70\% of their starting level.
  \item \emph{Tumor cleared}: the tumor at the end is at most 5\% of its starting size.
  \item \emph{Return}: the environment's reward summed over the episode.
  \item \emph{Total drug}: the sum of the doses over all steps, so one unit is full dose for one 6-hour step.
  \item \emph{Lowest normal-cell level}: the minimum normal-cell level during the episode, as a percentage of the starting level.
\item \emph{Final cell levels}: the normal and immune cells at the end of the episode.
\end{itemize}
We report means with 95\% confidence intervals across patients (1.96 standard errors). The raw step-by-step logs of every policy are saved, so the metrics and figures can be remade without rerunning anything. To check the pipeline, we re-ran the four fixed baselines independently on a second computer and obtained the same results as the original evaluation.

\subsection{Conventional RL Baselines}
To see whether the language model adds anything over a standard approach, we trained two small non-LLM agents with Stable-Baselines3: DQN and PPO. DQN, or Deep Q-Network, is a method that uses a neural network to assess the value of each state--action pair, $Q(s, a)$. It collects experience using an $\epsilon$-greedy policy, which takes the greedy action except for a proportion $\epsilon$ of the time, when it takes a random action. Each agent is a network with two hidden layers of 128 units. They use the same environment, the same five dose levels and the same history as runs 2 to 4, flattened into one vector and scaled. Their training reward adds the same constant penalty of 300 on death used in runs 2 and 4. Each agent was trained for 200{,}000 environment steps on a CPU with seed 0, then evaluated like every other policy on the test patients.

\section{Results}

\subsection{Fixed-Dose Baselines}
The four fixed policies (Table~\ref{tab:main}) show why we report survival first. Deaths fall as the drug increases: 61 of 100 patients die with no drug, 34 with half dose and 15 with full dose. In this simulator, the untreated tumor, not the drug, is what mostly kills patients. Even at full dose, the lowest normal-cell level averages about 79\% of its starting value, slightly higher than with no drug (75\%).

Return gives the opposite ranking, because it charges for every unit of drug. Full dose uses 518 units per patient and scores $-199$, while never treating uses none and scores $+77$. An early death also ends the episode, so no further penalties are collected. Untreated episodes last 273 steps on average, against 518 for full dose. Random dosing behaves like half dose, with the same survival (66 alive) and almost the same return ($-9$ versus $-10$).

\begin{table}[t]
  \caption{Baselines on the same 100 test patients. Cleared = tumor cleared; return is the environment reward summed over 600 steps (mean $\pm$ 95\% CI); drug = total dose units. Conv. = conventional (non-LLM) RL agent.}
  \label{tab:main}
  \small
  \setlength{\tabcolsep}{2.6pt}
  \begin{tabular}{lrrrr}
    \toprule
    Policy & Alive & Cleared & Return & Drug \\
    \midrule
    Never treat (A)         & 39 & 37\% & $+77 \pm 65$  & 0 \\
    Always half dose (C)    & 66 & 59\% & $-10 \pm 53$  & 211 \\
    Always full dose (E)    & 85 & 74\% & $-199 \pm 43$ & 518 \\
    Random dose             & 66 & 59\% & $-9 \pm 53$   & 209 \\
    \midrule
    Conv. DQN               & 78 & 61\% & $+8 \pm 85$   & 185 \\
    Conv. PPO               & 85 & 74\% & $+191 \pm 83$ & 137 \\
    \midrule
    Run 4 (MedGemma) & 85 & 73\% & $+74 \pm 76$ & 259 \\
    \bottomrule
  \end{tabular}
\end{table}

\subsection{Conventional RL Compared With the LLM}
The conventional PPO agent is a strong baseline. It keeps 85 patients alive, the same as full dose and PPO-trained MedGemma. It has the highest mean return of any policy ($+191 \pm 83$) and uses 137 units of drug, about half of MedGemma's 259 and about a quarter of full dose. It uses no drug on about 70\% of steps and full dose on about 20\%. DQN is more cautious: it keeps 78 patients alive, mostly at the 0.25 dose, with 185 units of drug and a return of $+8 \pm 85$. PPO trained for 200{,}000 environment steps in under two minutes on a CPU, while each language-model run took 6 to 10 hours on a GPU for at most 38{,}400 steps.

So in this simulator a small conventional agent matches the best language model on survival and beats it on drug use and return. This is one training run per agent, and the return intervals of several policies overlap, so we do not claim a significant difference.

\subsection{LLM Training Runs and Results}

% Source: TensorBoard logs and config.yaml in runs/*-seed0-*/ of
% github.com/scogold/LLM-Based-Reinforcement-Learning-for-Chemo-Dosing
\begin{table*}[t]
  \centering
  \footnotesize
  \setlength{\tabcolsep}{4pt}
  \caption{Training health for the four PPO runs (seed 0, 300 updates each).
    The first 5 updates train only the value head, so KL, clip fraction,
    explained variance and early stops are computed over updates 6--300.
    Steps/update is environment steps per update over the number of patients.
    Early stops count updates (of 295) that the target-KL check (0.05) ended
    before all optimizer steps. Penalty is the env reward plus a training-only
    death penalty of 300. Ratio error is the largest $|\pi_\theta/\pi_{\mathrm{old}} - 1|$
    before any optimizer step, a check that rollout and training log-probs
    agree. Hours are summed per-update compute time. VRAM is peak reserved
    CUDA memory. Episodes are training episodes that finished (death or the
    600-step limit). Shared settings: 4-bit base model, LoRA $r{=}16$,
    $\alpha{=}32$ on q/k/v/o projections, learning rate $10^{-5}$ (value head
    $10^{-4}$), clip 0.2, minibatch 16, $\gamma{=}0.99$, $\lambda{=}0.95$,
    entropy coefficient 0.01.}
  \label{tab:training-health}
  \begin{tabular}{l l c l c r r r r r r r r r}
    \toprule
    Run & Model & History & Reward & Steps/ & Epochs & Hours & VRAM  & Mean & Max & Clip  & Expl. & Early & Ratio \\
        &       &         &        & update &        &       & (GiB) & KL   & KL  & frac. & var.  & stops & error \\
    \midrule
    1 & Qwen3 8B    & No & Env & 64/4 & 4 & 6.3 & 10.7 & 0.0063 & 0.026 & 0.072 & 0.87 & 37  & 0.000 \\
    2 & Qwen3 8B    & Yes & Penalty & 128/8 & 2 & 8.7 & 10.7 & 0.0075 & 0.097 & 0.048 & 0.88 & 86  & 0.000 \\
    3 & Qwen3 8B    & Yes & Env & 128/8 & 2 & 9.3 & 10.7 & 0.0030 & 0.025 & 0.024 & 0.95 & 31  & 0.000 \\
    4 & MedGemma 4B & Yes & Penalty & 128/8 & 2 & 6.1 &  5.7 & 0.0101 & 0.058 & 0.085 & 0.80 & 104 & 0.000 \\
    \midrule
    \multicolumn{14}{l}{Training episodes finished: run 1 = 51, run 2 = 110, run 3 = 136, run 4 = 120.} \\
    \bottomrule
  \end{tabular}
\end{table*}

% Source: runs/eval-100patients/*.json of
% github.com/scogold/LLM-Based-Reinforcement-Learning-for-Chemo-Dosing
\begin{table*}[t]
  \centering
  \footnotesize
  \setlength{\tabcolsep}{5pt}
  \caption{Survival on the same 100 test patients (seeds 100--199) for each
    run, its untrained model, fixed-dose baselines and conventional RL
    baselines. DQN and PPO are Stable-Baselines3 MLP policies (two hidden
    layers of 128) over the same 5 doses and 6-step history, trained for
    200{,}000 environment steps with the same death penalty. All learned
    policies act greedily. A patient dies when the environment ends the episode because
    normal cells fall below 70\% of their starting level; otherwise the
    episode runs to the 600-step limit. Cleared means the final tumor is at
    most 5\% of its starting size. Treatable patients (46) are those who
    survive under always-full dose but die without treatment; every patient
    who survives without treatment survived under every policy, so these 46
    are the only patients any policy here saves. Total drug is the mean
    summed dose per patient. Saved and lost are paired against the run's
    untrained model: patients alive only under the trained policy, and alive
    only under the untrained one. $p$ is an exact two-sided McNemar test on
    those counts. Bold marks the best value in each column, with ties all
    bolded; for total drug it marks the lowest dose among policies with the
    best survival (85 alive), since never treating uses the least drug
    overall.}
  \label{tab:survival}
  \begin{tabular}{l l r r r r r r l}
    \toprule
    & & Alive & Cleared & Treatable & Total & \multicolumn{3}{c}{vs.\ untrained} \\
    \cmidrule(lr){7-9}
    Run & Policy & (of 100) & (of 100) & saved (of 46) & drug & Saved & Lost & $p$ \\
    \midrule
    \multicolumn{9}{l}{\emph{Fixed-dose baselines}} \\
    -- & Never treat (A)        & 39 & 37 &  0 &   0.0 & & & \\
    -- & Always half dose (C)   & 66 & 59 & 27 & 210.7 & & & \\
    -- & Always full dose (E)   & \textbf{85} & \textbf{74} & \textbf{46} & 517.8 & & & \\
    -- & Random dose            & 66 & 59 & 27 & 209.4 & & & \\
    \midrule
    \multicolumn{9}{l}{\emph{Conventional RL (MLP, history, death penalty)}} \\
    -- & DQN                    & 78 & 61 & 39 & 184.6 & & & \\
    -- & PPO                    & \textbf{85} & \textbf{74} & \textbf{46} & \textbf{137.5} & & & \\
    \midrule
    \multicolumn{9}{l}{\emph{Qwen3 8B, no history, env reward}} \\
    -- & Untrained              & 54 & 49 & 15 &  51.0 & & & \\
    1  & Trained                & 69 & 47 & 30 &  63.9 & 15 &  \textbf{0} & $6.1\times10^{-5}$ \\
    \midrule
    \multicolumn{9}{l}{\emph{Qwen3 8B, history}} \\
    -- & Untrained              & 60 & 54 & 21 &  80.9 & & & \\
    2  & Trained, death penalty & 64 & 53 & 25 &  48.3 &  5 &  1 & $0.22$ \\
    3  & Trained, env reward    & 41 & 40 &  2 &   3.8 &  0 & 19 & $3.8\times10^{-6}$ \\
    \midrule
    \multicolumn{9}{l}{\emph{MedGemma 4B, history}} \\
    -- & Untrained              & 54 & 48 & 15 &  86.3 & & & \\
    4  & Trained, death penalty & \textbf{85} & 73 & \textbf{46} & 258.6 & \textbf{31} &  \textbf{0} & $9.3\times10^{-10}$ \\
    \bottomrule
  \end{tabular}
\end{table*}

% Source: runs/eval-100patients/*.json of
% github.com/scogold/LLM-Based-Reinforcement-Learning-for-Chemo-Dosing
\begin{table*}[t]
  \centering
  \footnotesize
  \setlength{\tabcolsep}{4pt}
  \caption{Paired survival comparisons on the same 100 test patients (seeds
    100--199). For each pair of policies (A vs.\ B), every patient falls in
    one of four cells: alive under both, alive only under A, alive only
    under B, or dead under both. The exact two-sided McNemar test uses only
    the two discordant cells: under no difference, each discordant patient
    is equally likely to fall either way, so $p$ is a two-sided binomial test
    with probability 0.5. Holm-adjusted $p$ corrects for all fourteen comparisons
    in the table. $^\dagger$Same reward, but run~1 used smaller
    updates (64 steps from 4 patients, 4 epochs vs.\ 128 from 8 and 2
    epochs), so this pair does not isolate the prompt. $^\ddagger$Differs in
    prompt, reward and update size. $^\S$Same model, prompt and
    update settings; only the training reward differs (env reward plus a
    death penalty of 300 vs.\ env reward alone). DQN and PPO are Stable-Baselines3 MLP policies trained for
    200{,}000 environment steps with the same death penalty and evaluated
    greedily on the same patients.}
  \label{tab:mcnemar}
  \begin{tabular}{l l r r r r l l}
    \toprule
    & & \multicolumn{2}{c}{Concordant} & \multicolumn{2}{c}{Discordant} & & \\
    \cmidrule(lr){3-4} \cmidrule(lr){5-6}
    Policy A & Policy B & \shortstack{Both\\alive} & \shortstack{Both\\dead} &
      \shortstack{Only A\\alive} & \shortstack{Only B\\alive} &
      $p$ & \shortstack{Holm-\\adjusted $p$} \\
    \midrule
    \multicolumn{8}{l}{\emph{Trained vs.\ untrained}} \\
    Run 1 (Qwen3 8B)    & Untrained, no history & 54 & 31 & 15 &  0 & $6.1\times10^{-5}$  & $4.9\times10^{-4}$ \\
    Run 2 (Qwen3 8B)    & Untrained, history& 59 & 35 &  5 &  1 & $0.22$              & $0.66$ \\
    Run 3 (Qwen3 8B)    & Untrained, history& 41 & 40 &  0 & 19 & $3.8\times10^{-6}$  & $3.8\times10^{-5}$ \\
    Run 4 (MedGemma 4B) & Untrained, history & 54 & 15 & 31 &  0 & $9.3\times10^{-10}$ & $1.3\times10^{-8}$ \\
    \midrule
    \multicolumn{8}{l}{\emph{History vs.\ no history (Qwen3 8B)}} \\
    Untrained, history  & Untrained, no history          & 54 & 40 &  6 &  0 & $0.031$             & $0.19$ \\
    Run 3 (env reward)  & Run 1 (env reward)$^\dagger$   & 41 & 31 &  0 & 28 & $7.5\times10^{-9}$  & $9.7\times10^{-8}$ \\
    Run 2 (penalty)     & Run 1 (env reward)$^\ddagger$  & 64 & 31 &  0 &  5 & $0.062$             & $0.25$ \\
    \midrule
    \multicolumn{8}{l}{\emph{Death penalty vs.\ env reward (Qwen3 8B, history)}} \\
    Run 2 (penalty)     & Run 3 (env reward)$^\S$        & 41 & 36 & 23 &  0 & $2.4\times10^{-7}$  & $2.9\times10^{-6}$ \\
    \midrule
    \multicolumn{8}{l}{\emph{MedGemma 4B vs.\ Qwen3 8B (history prompt)}} \\
    Run 4 (MedGemma 4B)    & Run 2 (Qwen3 8B)            & 64 & 15 & 21 &  0 & $9.5\times10^{-7}$  & $1.0\times10^{-5}$ \\
    Untrained MedGemma 4B  & Untrained Qwen3 8B          & 54 & 40 &  0 &  6 & $0.031$             & $0.19$ \\
    \midrule
    \multicolumn{8}{l}{\emph{Run 4 vs.\ fixed-dose baselines}} \\
    Run 4 (MedGemma 4B) & Always full dose (E)           & 85 & 15 &  0 &  0 & $1$                 & $1$ \\
    Run 4 (MedGemma 4B) & Always half dose (C)           & 66 & 15 & 19 &  0 & $3.8\times10^{-6}$  & $3.8\times10^{-5}$ \\
    \midrule
    \multicolumn{8}{l}{\emph{Run 4 vs.\ conventional RL}} \\
    Run 4 (MedGemma 4B) & PPO (MLP)                      & 85 & 15 &  0 &  0 & $1$                 & $1$ \\
    Run 4 (MedGemma 4B) & DQN (MLP)                      & 78 & 15 &  7 &  0 & $0.016$             & $0.11$ \\
    \bottomrule
  \end{tabular}
\end{table*}

% Source: runs/eval-100patients/*.json and runs/rl-baselines-s100-199/*.json of
% github.com/scogold/LLM-Based-Reinforcement-Learning-for-Chemo-Dosing
\begin{table*}[t]
  \centering
  \scriptsize
  \setlength{\tabcolsep}{1.9pt}
  \caption{Normal (N), immune (I) and tumor (T) cells over time for every
    policy, averaged over all 100 test patients (seeds 100--199), from the
    true simulator state. When a patient dies, their normal and immune cells
    count as 0 from then on and their tumor stays at its level at death.
    Every patient starts at N $=0.9$, T $=0.2$ and I $=0.005$ (simulator
    units); T is given as a percentage of its starting size, so values above
    100 mean the average tumor is larger than at the start. Days assume 6
    hours per step (day 150 $=$ step 600, the end of the episode). Alive is
    the number of patients alive at day 150. Bold marks the best value in
    each column (highest alive, N and I; lowest T), with ties at the shown
    precision all bolded. Penalty is the env reward plus a training-only death penalty of 300.}
  \label{tab:cells-all}
  \begin{tabular}{l l r r r r r r r r r r r r r r r r}
    \toprule
    & & & \multicolumn{3}{c}{Day 30} & \multicolumn{3}{c}{Day 60} & \multicolumn{3}{c}{Day 90} & \multicolumn{3}{c}{Day 120} & \multicolumn{3}{c}{Day 150} \\
    \cmidrule(lr){4-6} \cmidrule(lr){7-9} \cmidrule(lr){10-12} \cmidrule(lr){13-15} \cmidrule(lr){16-18}
    Run & Policy & Alive & N & I & T\% & N & I & T\% & N & I & T\% & N & I & T\% & N & I & T\% \\
    \midrule
    \multicolumn{18}{l}{\emph{Fixed-dose baselines}} \\
    -- & Never treat (A) & 39 & 0.409 & 0.476 & 139.0 & 0.391 & 0.589 & 123.9 & 0.397 & 0.630 & 120.8 & 0.392 & 0.633 & 120.2 & 0.393 & 0.635 & 119.7 \\
    -- & Always half (C) & 66 & 0.601 & 0.610 & 91.6 & 0.612 & 0.696 & 74.3 & 0.618 & 0.728 & 68.1 & 0.624 & 0.746 & 65.0 & 0.627 & 0.755 & 63.7 \\
    -- & Always full (E) & \textbf{85} & 0.725 & 0.687 & \textbf{63.2} & 0.762 & 0.777 & \textbf{42.7} & 0.776 & 0.810 & \textbf{35.8} & 0.783 & 0.823 & \textbf{32.8} & 0.787 & 0.832 & \textbf{30.8} \\
    -- & Random dose & 66 & 0.594 & 0.605 & 92.3 & 0.611 & 0.695 & 75.1 & 0.617 & 0.725 & 69.1 & 0.624 & 0.744 & 65.8 & 0.627 & 0.755 & 64.5 \\
    \midrule
    \multicolumn{18}{l}{\emph{Conventional RL (MLP, history, death penalty)}} \\
    -- & DQN & 78 & 0.686 & 0.729 & 84.6 & 0.698 & 0.849 & 67.3 & 0.712 & 0.900 & 60.9 & 0.717 & 0.920 & 58.7 & 0.719 & 0.929 & 57.4 \\
    -- & PPO & \textbf{85} & \textbf{0.753} & \textbf{0.887} & 66.7 & \textbf{0.801} & \textbf{1.156} & 45.3 & \textbf{0.819} & \textbf{1.248} & 37.6 & \textbf{0.827} & \textbf{1.284} & 34.3 & \textbf{0.832} & \textbf{1.308} & 32.4 \\
    \midrule
    \multicolumn{18}{l}{\emph{Qwen3 8B, no history, env reward}} \\
    -- & Untrained & 54 & 0.498 & 0.538 & 112.1 & 0.519 & 0.685 & 94.7 & 0.529 & 0.791 & 89.3 & 0.534 & 0.826 & 87.4 & 0.539 & 0.852 & 85.7 \\
    1 & Trained & 69 & 0.590 & 0.655 & 109.6 & 0.615 & 0.829 & 92.2 & 0.625 & 0.874 & 87.8 & 0.632 & 0.902 & 83.8 & 0.629 & 0.915 & 82.4 \\
    \midrule
    \multicolumn{18}{l}{\emph{Qwen3 8B, history}} \\
    -- & Untrained & 60 & 0.562 & 0.602 & 101.9 & 0.577 & 0.730 & 84.0 & 0.594 & 0.846 & 78.1 & 0.595 & 0.903 & 76.2 & 0.594 & 0.932 & 74.7 \\
    2 & Trained, penalty & 64 & 0.556 & 0.629 & 108.9 & 0.595 & 0.825 & 87.7 & 0.614 & 0.911 & 78.9 & 0.621 & 0.946 & 75.6 & 0.619 & 0.960 & 73.5 \\
    3 & Trained, env reward & 41 & 0.437 & 0.514 & 133.0 & 0.422 & 0.632 & 119.4 & 0.409 & 0.647 & 116.6 & 0.413 & 0.667 & 114.5 & 0.414 & 0.673 & 114.0 \\
    \midrule
    \multicolumn{18}{l}{\emph{MedGemma 4B, history}} \\
    -- & Untrained & 54 & 0.512 & 0.553 & 111.7 & 0.514 & 0.648 & 95.5 & 0.519 & 0.681 & 90.2 & 0.522 & 0.693 & 88.9 & 0.523 & 0.695 & 88.3 \\
    4 & Trained, penalty & \textbf{85} & 0.727 & 0.705 & 64.1 & 0.784 & 0.994 & 43.3 & 0.813 & 1.173 & 36.2 & 0.826 & 1.264 & 33.2 & \textbf{0.832} & 1.295 & 31.1 \\
    \bottomrule
  \end{tabular}
\end{table*}

We ran four experiments using PPO to train our models. Each of these fine-tuning experiments was run locally on an NVIDIA RTX 5080 GPU with 16 GB of VRAM. The training runs took between 6 and 10 GPU hours each. For our training setup, we fine-tuned LoRA adapters. A LoRA adapter adds a trainable low-rank update to selected weight matrices while the original weights stay frozen, which allows efficient fine-tuning of large models. Additionally, we quantized the model weights to 4-bit to save VRAM. We trained all adapters using a shared learning rate and batch size. See Table~\ref{tab:training-health} for more detailed information about the training. We evaluated the models' overall performance on 100 test patients over a period of 150 days.

Our first experiment, labeled run 1, used Qwen3 8B as the base model with a prompt that included only the patient's current state. In the next experiment, run 2, we also included a few data points from the patient's history in the prompt, and we used our modified reward function, which adds a constant penalty of 300 when a patient dies. In the third experiment, run 3, we included patient history and the original reward. In run 4, we switched the base model to MedGemma 4B and used the history prompt with the modified reward. Run~4 was the best-performing LLM policy, so we use it for the comparisons with baselines.

Survival varied widely across runs (Table~\ref{tab:survival}). It was highest for MedGemma 4B trained with the modified reward and history prompt (run~4, 85 alive), tied with conventional PPO and the always-full-dose baseline. Among the trained models, it was lowest for Qwen3 8B trained with history and the original environment reward (run~3, 41 alive).

To compare differences between policies, we performed two-sided McNemar tests on survival (see Table~\ref{tab:mcnemar}). These tests show the concordant and discordant results, meaning which patients survived or died under both policies, and the number of patients who survived under only one of the two policies. One interesting result is that 39 ``easy patients'' survived in every case, including when they were not treated at all. There were also 15 ``hard patients'' who died in every scenario regardless of treatment. Therefore, the policies differ in survival on just 46 of the patients.

The first set of tests measured the difference between trained and untrained LLMs, meaning the LLMs that were post-trained with reinforcement learning versus the ones that were not. The trained models outperformed the untrained models on survival in three of the four tests. MedGemma 4B outperformed its untrained version by the largest margin, saving 31 additional patients. The only model that underperformed its untrained baseline was Qwen3 8B with the history prompt and the original environment reward. Under this model, 19 fewer patients survived than under the off-the-shelf version with the same prompt.

The next evaluation judges whether the ``death penalty'' reward improves upon the original reward function. In this case, we compare two runs with the history prompt on Qwen3 8B, and we find that 23 more patients survive with the reward that adds a constant death penalty. This difference is significant (Holm-adjusted $p = 2.9 \times 10^{-6}$) and supports the modified reward.

The next set of tests looks at whether adding patient history to the prompt helps. We ran these comparisons only on Qwen3 8B, since MedGemma 4B was trained only with the history prompt. For the untrained model, history helped slightly: 6 more patients survived with it and none survived only without it ($p = 0.031$), but this does not hold after Holm correction ($p = 0.19$). The comparisons between trained runs point the other way, but neither isolates the prompt. Run~1 (no history) kept 28 more patients alive than run~3 (history), with the same env reward, but run~1 also used smaller updates and half as many environment steps. Run~1 also kept 5 more patients alive than run~2, but that difference is not significant ($p = 0.062$) and the two runs differ in prompt, reward and update size. The most notable pattern is that run~1 did not collapse under the flawed env reward, while run~3 did. Since both runs used the same reward, this suggests that history, larger updates or longer training made it easier for the model to learn the reward's preference for withholding treatment, but our runs cannot tell which. Whether history helps a trained model therefore remains an open question, which a clean ablation that changes only the prompt could answer.

The next set of tests compares the two base models. When post-trained under the same conditions, MedGemma 4B outperformed Qwen3 8B by a wide margin, with 21 additional surviving patients. Among the off-the-shelf versions, Qwen3 8B outperformed MedGemma 4B by 6 patients. One possible explanation is that both models received the same number of updates and environment steps, and MedGemma 4B, with about half the parameters, may adapt more per update. Table~\ref{tab:training-health} is consistent with this: MedGemma had the highest mean KL divergence, clip fraction and early-stop count of any run, so its policy changed more at each update. At this compute budget MedGemma 4B is the clear winner, though it is unclear whether the larger model could outperform the smaller one with a larger compute budget.

To compare the post-trained LLM results to the fixed baselines, we focus on run 4: MedGemma 4B with a history prompt and the modified reward. Run~4 keeps 19 more patients alive than the half-dose baseline (Holm-adjusted $p = 3.8 \times 10^{-5}$) and exactly the same 85 patients as the full-dose baseline.

Comparing our best run to conventional reinforcement learning demonstrates some of the limitations of this approach. The MLP trained with PPO achieves a survival rate equal to that of our post-trained MedGemma 4B model. MedGemma 4B keeps 7 more patients alive than the MLP trained with DQN, though this difference is not significant after Holm correction ($p = 0.11$). These MLPs are much smaller than the LLMs we have focused on. Whether the LLMs would pull ahead of the MLPs with a larger compute budget remains to be seen.

Survival rate is not the only important metric when considering chemotherapy dosing. Among policies with similar survival, those that also preserve normal cells and the immune response are preferable. In Table~\ref{tab:cells-all}, we evaluate all of our experiments on the basis of surviving normal cells (N), immune cells (I), and tumor cells (T) over time. Since many patients die during the experiments, especially under the lower-performing policies, we represent deceased patients as having no normal or immune cells, and we keep the tumor cells at the level they had when the patient died.

The MLP trained with PPO has the most normal and immune cells at every time point (tied with run~4 for normal cells at day 150), but not the smallest tumor: always-full-dose and run~4 keep the average tumor slightly smaller throughout. Among the LLMs, run~4 (MedGemma 4B) beats every Qwen3 8B run on all three cell types, matching the survival results, and among the Qwen3 8B history runs, the modified reward (run~2) beats the original reward (run~3) on all three.

The cell data also reveal a weakness of the always-full-dose baseline: it keeps patients alive, but at a cost to their healthy cells. At day 150, conventional PPO and run~4 both end with about 6\% more normal cells and about 55\% more immune cells than full dose, with the same number of survivors. This comparison is not distorted by differences in who survives: the 15 patients who die under these three policies are the same 15 who die under every policy, so full dose, conventional PPO and run~4 keep exactly the same 85 patients alive. The differences in normal and immune cells therefore come from how each policy treats the same survivors.

\subsection{Dose Choices and Patient Trajectories}

\begin{figure}[t]
  \centering
  \includegraphics[width=\linewidth]{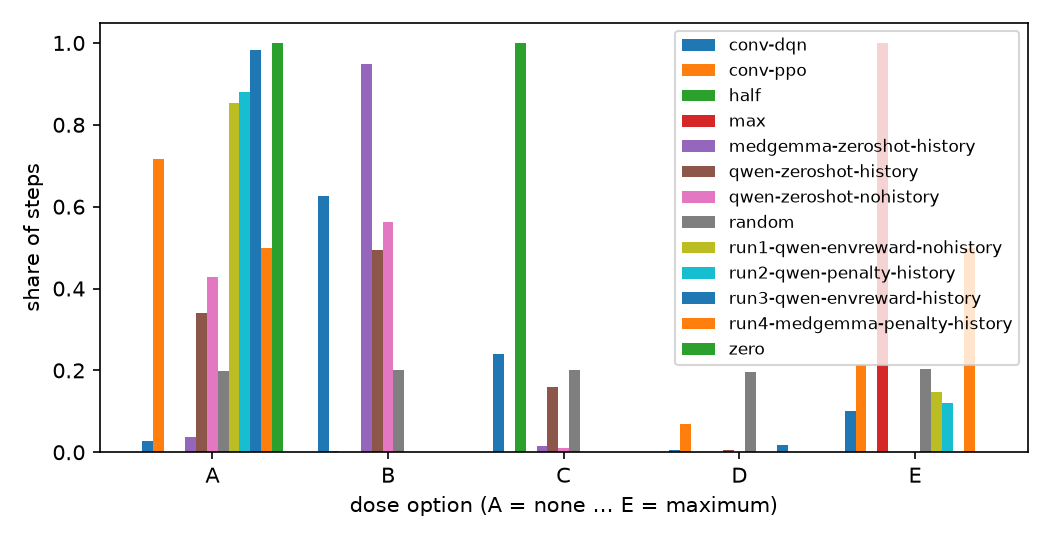}
  \caption{Share of steps at each dose option, per policy, on the 100 test patients.}
  \Description{Bar chart of the share of steps at each of five dose options for each policy.}
  \label{fig:doses}
\end{figure}

\paragraph{Dose choices.}
Figure~\ref{fig:doses} shows the share of steps at each dose option for every policy. Untrained models mostly choose low doses. The trained language models, and the conventional PPO agent, drop the middle doses and switch between none and full dose. DQN prefers the low and middle doses, mostly 0.25 and 0.5.

\begin{figure}[t]
  \centering
  \includegraphics[width=\linewidth]{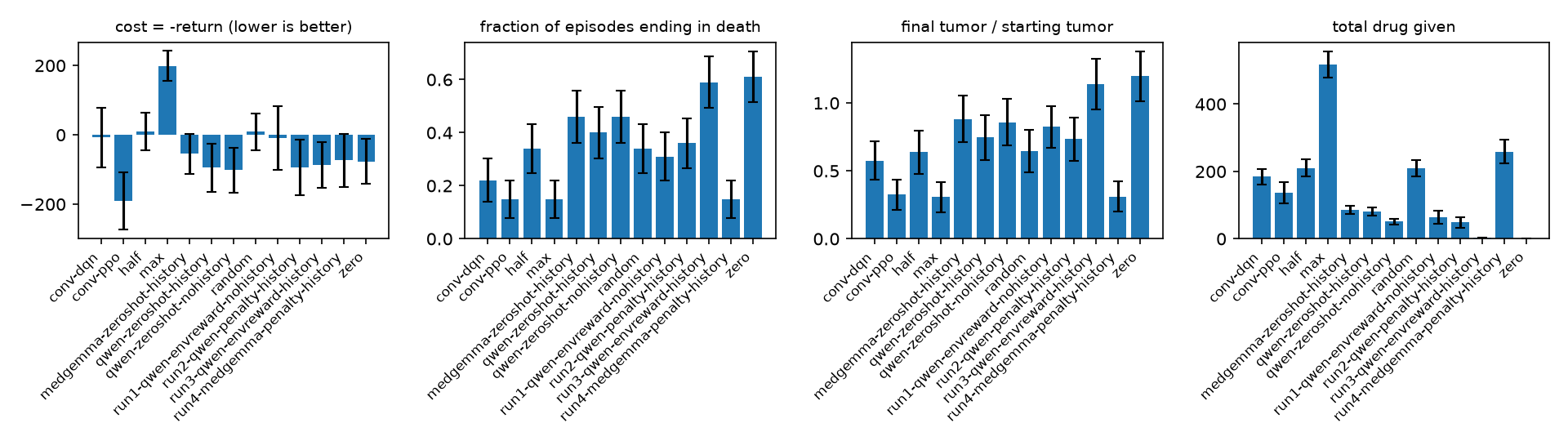}
  \caption{Headline metrics per policy on the 100 test patients (mean with 95\% CI). The first panel shows cost, the negative of return, so lower is better.}
  \Description{Bar charts of return, death rate, final tumor ratio and total drug for each policy.}
  \label{fig:metrics}
\end{figure}

\paragraph{Headline metrics.}
Figure~\ref{fig:metrics} shows bar charts of cost (the negative of return, lower is better), the death rate, the final tumor size relative to the start, and the total drug, each with a 95\% interval.

\begin{figure}[t]
  \centering
  \includegraphics[width=\linewidth]{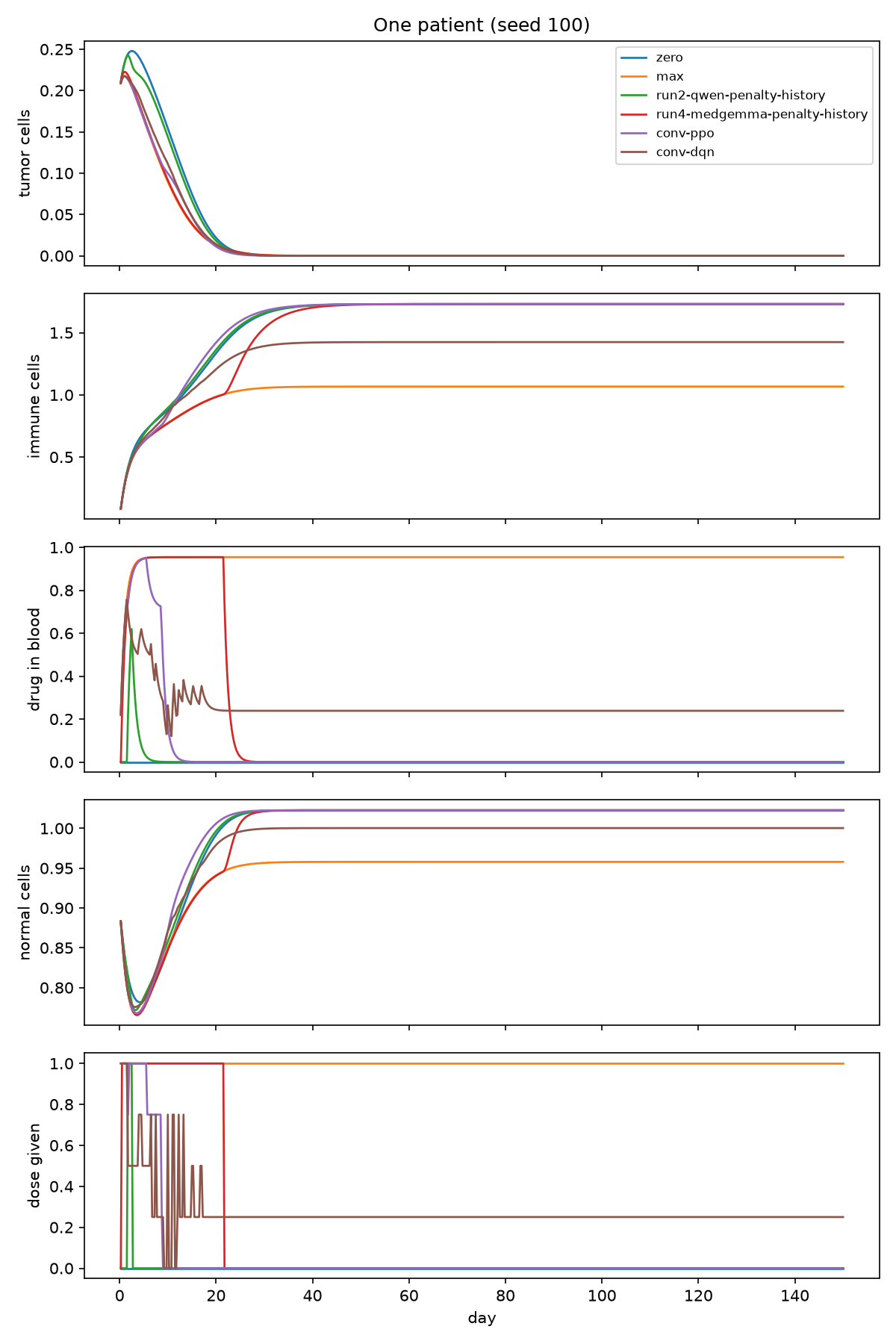}
  \caption{Cell populations, drug level and dose over 150 days for one test patient (seed 100), for six policies: never treat, full dose, Run 2 (Qwen), Run 4 (MedGemma), and the conventional PPO and DQN agents.}
  \Description{Line charts of tumor, normal and immune cells over 150 days for several policies.}
  \label{fig:cells}
\end{figure}

\paragraph{Cell populations over time.}
Figure~\ref{fig:cells} shows the tumor, normal and immune cells, the drug level and the dose over 150 days for one test patient (seed 100). In this patient, every policy shown clears the tumor within about 30 days; the policies differ afterwards. Conventional PPO stops the drug after about 9 days and PPO-trained MedGemma after about 22 days, and both end with the most normal and immune cells (immune cells about 1.7). Full dose keeps the most drug in the blood and ends with the fewest immune cells (about 1.1). Conventional DQN keeps a small constant dose for the whole episode and ends in between (about 1.4).

\section{Conclusion}

\subsection{Summary}
We fine-tuned open language models with PPO to choose chemotherapy doses in
the AhnChemoEnv simulator, training 4-bit LoRA adapters on a single consumer
GPU and evaluating every policy on the same 100 unseen patients. Three
findings stand out. First, the environment's reward was flawed: it scored
letting hard-to-treat patients die above saving them, and a model trained on
it learned to stop treating (run~3 gave no drug on 98\% of steps). Adding a
constant death penalty during training corrected this, and with the same
model, prompt and update settings it kept 23 more patients alive. Second, RL
fine-tuning substantially improved the language models. MedGemma 4B went from
54 to 85 of 100 patients alive (31 saved, none lost) and saved all 46 patients
whose survival depends on treatment. Third, the smaller medical model
outperformed the larger general one: under identical training, MedGemma 4B
kept 21 more patients alive than Qwen3 8B, even though the untrained
MedGemma was the weaker starting point.

Trained MedGemma matched always-full-dose chemotherapy on survival while using
half the drug and preserving more normal and immune cells. It did not,
however, beat a small conventional PPO agent, which saved the same patients
with less drug and faster immune recovery. In this simulator, the language
model reaches the level of conventional RL but has not yet shown an advantage
over it.

\subsection{Limitations}
Our results come from a simulator. AhnChemoEnv is a set of ordinary
differential equations that captures the trade-off between killing the tumor
and harming healthy tissue, but it is not a model of any real patient, and we
do not expect the policies to transfer directly to clinical data. 

Each configuration was trained once, with a single seed, so we cannot separate
the effect of a design choice from run-to-run variation. The evaluation uses
100 patients, and most comparisons rest on the 46 patients whose survival
depends on treatment; 39 survive under every policy and 15 die under every
policy. Several comparisons are also confounded. Run~1 used smaller updates
than runs 2--4, so no pair of runs isolates the effect of the history prompt,
and the death penalty was set to a single value (300) rather than tuned.

Compute limited what we could try. The language models were trained on at
most 38{,}400 environment steps, against 200{,}000 for the conventional
agents, so the comparison with conventional RL is not at equal training
budgets. We trained 4- and 8-billion-parameter models with low-rank adapters
in 4-bit precision, and did not test larger models, longer training or other
RL algorithms.

The policies in this paper are trained and tested only in a simulator, and are not intended for clinical use. Using such a policy to inform real dosing would require, at a minimum, simulators fitted to and validated against patient data, testing on retrospective clinical records, and prospective trials with clinicians making the final decisions. Each step would also need to show that the policy is safe for patients unlike those it was trained on.

\subsection{Future Work}
The most direct next steps address these limitations: train each
configuration with several seeds, run a clean history ablation that changes
only the prompt, and sweep the size of the death penalty. Comparing language
models and conventional agents at equal numbers of environment steps would
show whether the language model's prior knowledge makes it more
sample-efficient, which is the main reason to use one. Evaluating in the
simulator's noisier settings, where observations are masked or perturbed,
would test whether the trend information in the prompt helps when the state
is uncertain. Beyond that, larger base models, longer training, other RL
algorithms such as GRPO, and allowing the model to reason before it answers
could all change the comparison with conventional RL.

\subsection{Final Remarks}
Language models can learn to dose chemotherapy through reinforcement learning,
but how well they learn depends heavily on the reward they are given. With a
corrected reward, a 4-billion-parameter medical model trained on one consumer
GPU learned to save every patient that full-dose chemotherapy saves, with half
the drug and healthier immune systems. Whether language models can go beyond
conventional RL, rather than only match it, remains an open question that
larger and more carefully controlled experiments can answer.

\end{document}